# A State-Resolved Dataset for Bilateral Flapping-Wing Aerodynamics

Haichuan Li
haichuan.li@evenrobot.com
https://haichuan.evenrobot.com/blog/flapstate/

***Abstract*—Flapping-wing robots couple rapid bilateral wing motion, body dynamics and unsteady aerodynamic loading, and models for force estimation, state estimation and control need data that expose these variables together. We introduce FlapKAD-State, a state-resolved synthetic dataset of 2,000 curated rigid-wing free-flight episodes and 720,152 valid time steps at 50 Hz. Each episode synchronizes bilateral flap and twist angles, their angular velocities, local-frame body velocity, world-frame body angular velocity, and independently resolved left and right aerodynamic forces generated by a fully specified quasi-steady blade-element model. The release provides episode-level partitions, variable-length masks, channel definitions, units, coordinate conventions and quality documentation, together with a protocol for testing aerodynamic consistency against physical flapping-wing data in non-dimensional, stroke-phase coordinates. Three benchmark families use the same episodes: bidirectional wing–force mapping, state-enriched force prediction, and coupled wing–force–body dynamics. Across linear, recurrent, temporal-mixing, sparse-identification and continuous-time models, richer physical state does not produce architecture-independent gains: explicit wing rates add little beyond a long wing-angle history, body motion helps linear force prediction substantially, and TSMixer is the strongest complete-state force predictor. Bilateral force history consistently improves Ridge body-motion forecasting and helps Neural ODE at longer horizons, but not GRU.**

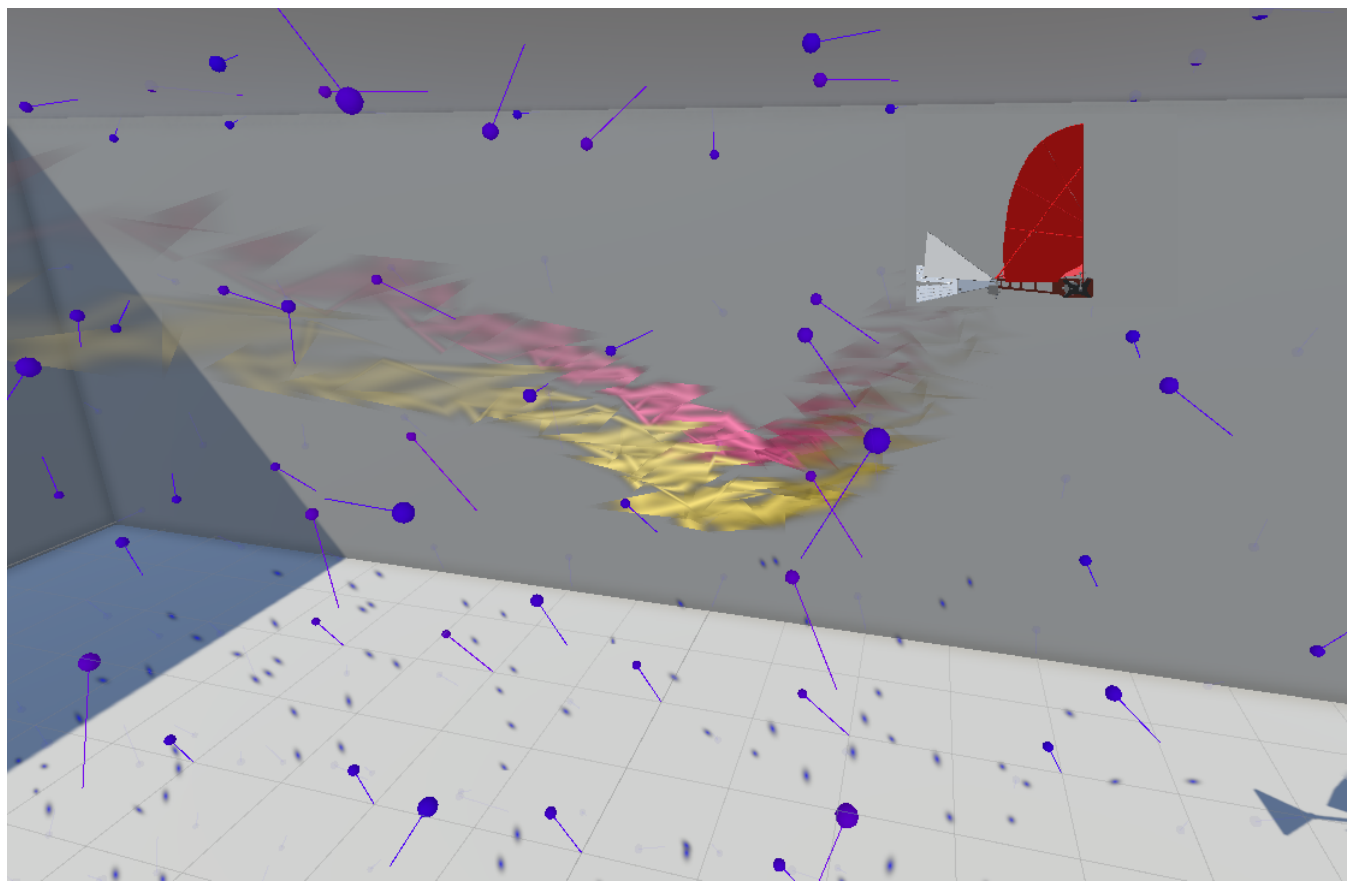

Fig. 1. **A recorded free-flight episode in the simulator.** The vehicle flies freely under the altitude, roll and pitch controllers while both wings follow the prescribed flap–twist schedule. The coloured ribbons trace the left (yellow) and right (pink) wing tips over successive wingbeats, showing the bilateral stroke and the body's drift that the dataset records as wing state and motion.

## I. Introduction

Flapping-wing robots generate lift through unsteady interactions among wing motion, aerodynamic loading and body dynamics [10, 14]. Force estimation, state estimation and control on these platforms all require models of how the three interact. Physical experiments measure them only in part: a force sensor constrains the body, free flight leaves the wing loads unobserved, and each rig covers a narrow range of kinematics. Simulation removes these limits, because every variable is available at every step and the operating range is set by design.

Existing flapping-wing datasets are each organised around one task, mapping kinematics to force, reconstructing motion from force, or estimating state from onboard sensors, and expose the variables that task needs. Two questions central to flapping-wing robotics therefore cannot be posed on a common footing: how much body state adds to force prediction, and how much force observations add to predicting future motion.

We introduce **FlapKAD-State**, a state-resolved dataset for flapping-wing aerodynamics and coupled wing–force–body dynamics. It contains 2,000 variable-length free-flight episodes and 720,152 valid steps at 50 Hz. Each episode synchronizes bilateral wing angles and rates, local-frame body velocity, world-frame body angular velocity, and left and right vertical aerodynamic forces, all generated by a fully specified quasi-steady blade-element model. One episode-level partition serves three benchmark families: bidirectional wing–force mapping, state-conditioned aerodynamic response, and coupled wing–force–body dynamics (Fig. 2). Our contributions are:

1) **A synchronized wing–body–force interface.** A 14-dimensional wing–body state and a two-dimensional bilateral force target, recorded at the same step over 2,000 episodes, with documented units, frames and masks.
2) **Three connected benchmark families** on the same episodes, which isolate the predictive value of wing rates, body motion and force history under one evaluation protocol.
3) **A cross-domain consistency protocol.** Non-dimensional groups, stroke-phase resampling and a single-scale test on the normal-force coefficient place the simulated forces and physical flapping-wing measurements in common coordinates, so that models trained on the dataset can be checked against real.
4) **Reference results** across linear, recurrent, temporal-mixing, sparse-identification and continuous-time models, showing that the value of richer physical state depends on the model class.

## II. Related Work

**Flapping-wing aerodynamic modeling.** Flapping loads arise from translational, rotational, added-mass, wake-history, aeroelastic and body-motion effects, producing phase-dependent responses that steady or memoryless models represent poorly [10, 14]. System-identification, recurrent state-space, neural-surrogate, reduced-order and data-driven quasi-steady methods have been developed for prediction, model discovery and kinematic optimization [3, 11, 8]. These studies establish the importance of physical context but usually organize data around a single platform, flow regime or modeling.

**Open flapping-wing resources.** Force-resolved robotic-wing datasets provide synchronized kinematics, forces and moments [2, 3, 15]. Flow-resolved experiments provide PIV fields for robotic wing sweeps and deformable membrane wings, while animal-flight and robotic-flight resources provide force, kinematic and pose measurements. These expose different subsets of flow, wing, force, body or sensing variables. FlapKAD-State complements them by preserving bilateral wing motion, rates, body motion and bilateral force.

**Temporal forecasting.** The evaluated references span recurrent and temporal-convolutional models [7, 1], linear and modern forecasting architectures [19, 17, 13, 18, 12], temporal–channel mixing [6, 16], and sparse or continuous-time dynamics [4, 9, 5]. We use them to examine how physical information, horizon and dynamical assumptions affect prediction, not to propose another architecture.

## III. Dataset and State Representation

### *A. Simulation*

Episodes are generated in Unity with the PhysX rigid-body engine at a fixed step of $\Delta t = 0.02$ s, and every quantity is logged at that same step. The vehicle is a free rigid body with two rigid flat-plate wings. Wing motion is prescribed: at each step the flap and twist angles follow a phase-locked kinematic schedule, the two wings are mirror images, and the logged wing rates are finite differences of the prescribed angles. Altitude, roll and pitch controllers act through the schedule parameters, including a differential flap command, and each episode draws its flap amplitude, twist centre, twist scale, phase lead and bias independently.

The aerodynamic load on each wing comes from a quasi-steady blade-element model evaluated at a sampling point. The relative flow at that point, including the contribution of body motion, is resolved into chordwise, normal and spanwise components, which give the local angle of attack $\alpha_d$ and flow speed $U_d$ for wing $d \in \{L, R\}$. The lift coefficient follows a thin-airfoil law with stall saturation and post-stall reduction, and the drag coefficient is a function of $\alpha_d$ (Appendix **??**). Each wing's force is applied to the body at its sampling point and recorded in the same step, so wing motion, body state and bilateral load are synchronized by construction.

### *B. State and force interface*

The released state and target are

$$
\begin{aligned}
\mathbf{s}(t) &= \left[\mathbf{q}; \dot{\mathbf{q}}; \mathbf{v}_{\text{local}}; \boldsymbol{\omega}_{\text{world}}\right] \in \mathbb{R}^{14}, \\
\mathbf{F}(t) &= \left[F_{L,y}, F_{R,y}\right] \in \mathbb{R}^{2},
\end{aligned}
\tag{1}
$$

where $\mathbf{q} = [\phi_L, \theta_L, \phi_R, \theta_R]$ contains the flap and twist angles, $\dot{\mathbf{q}}$ their rates, $\mathbf{v}_{\text{local}}$ the body linear velocity in the body frame, and $\boldsymbol{\omega}_{\text{world}}$ the body angular velocity in the world frame. $F_{d,y}$ is the vertical (world $y$) component of the aerodynamic force on wing $d$. Auxiliary channels—$\alpha_d$, $U_d$, the wing-normal and tangential force components, and body attitude—are released alongside for physical analysis and are not benchmark inputs.

Episodes have variable length, and a mask marks the valid records. The release includes episode-level partitions, channel definitions, units, coordinate conventions and quality audits. Partitions are assigned before windows are constructed, so overlapping windows from one episode never span two partitions. Channels are standardized with statistics from valid training records and applied unchanged to validation and test.

### *C. Cross-domain consistency protocol*

A model trained on simulated forces is useful for a physical platform only insofar as the two obey the same aerodynamic law. We define a test that compares the dataset with physical flapping-wing measurements before any learning, in three steps.

*Non-dimensional matching.* For each platform we report the Reynolds number and the reduced frequency at the wing tip,

$$
\mathrm{Re} = \frac{U_{\text{tip}}\, c}{\nu}, \qquad k = \frac{\pi f c}{U_{\text{tip}}} = \frac{\pi c}{4 \Phi\, r_{\text{tip}}}, \tag{2}
$$

with $c$ the chord, $\nu$ the kinematic viscosity, $f$ the wingbeat frequency, $\Phi$ the stroke amplitude and $r_{\text{tip}}$ the tip radius, together with the realized range of $|\alpha|$. Platforms whose groups overlap are candidates for transfer.

*Stroke-phase coordinates.* Each trajectory is resampled onto $n_\varphi = 32$ uniform points per stroke, so that windows, histories and forecast horizons cover the same fraction of a wingbeat on every platform regardless of its frequency.

*Single-scale law test.* For each sample we form $\tilde{C}_N = F_N/U^2$ from the wing-normal force, so that platform constants such as fluid density and wing area enter only as a multiplicative scale. Partitioning $|\alpha|$ into bins $\{B_k\}$, let $m_k^d$ be the median of $\tilde{C}_N$ in bin $k$ for domain $d \in \{\text{sim}, \text{phys}\}$, over the bins $\mathcal{K}$ populated by both domains. The scale is absorbed in closed form,

$$
\hat{\gamma} = \frac{\sum_{k \in \mathcal{K}} m_k^{\text{sim}} m_k^{\text{phys}}}{\sum_{k \in \mathcal{K}} \left(m_k^{\text{phys}}\right)^2}, \tag{3}
$$

and agreement is measured by the Pearson correlation of $(m_k^{\text{sim}}, m_k^{\text{phys}})$ and the shape coefficient

$$
R_{\text{shape}}^2 = 1 - \frac{\sum_{k \in \mathcal{K}} \left(m_k^{\text{sim}} - \hat{\gamma}\, m_k^{\text{phys}}\right)^2}{\sum_{k \in \mathcal{K}} \left(m_k^{\text{sim}} - \bar{m}^{\text{sim}}\right)^2}. \tag{4}
$$

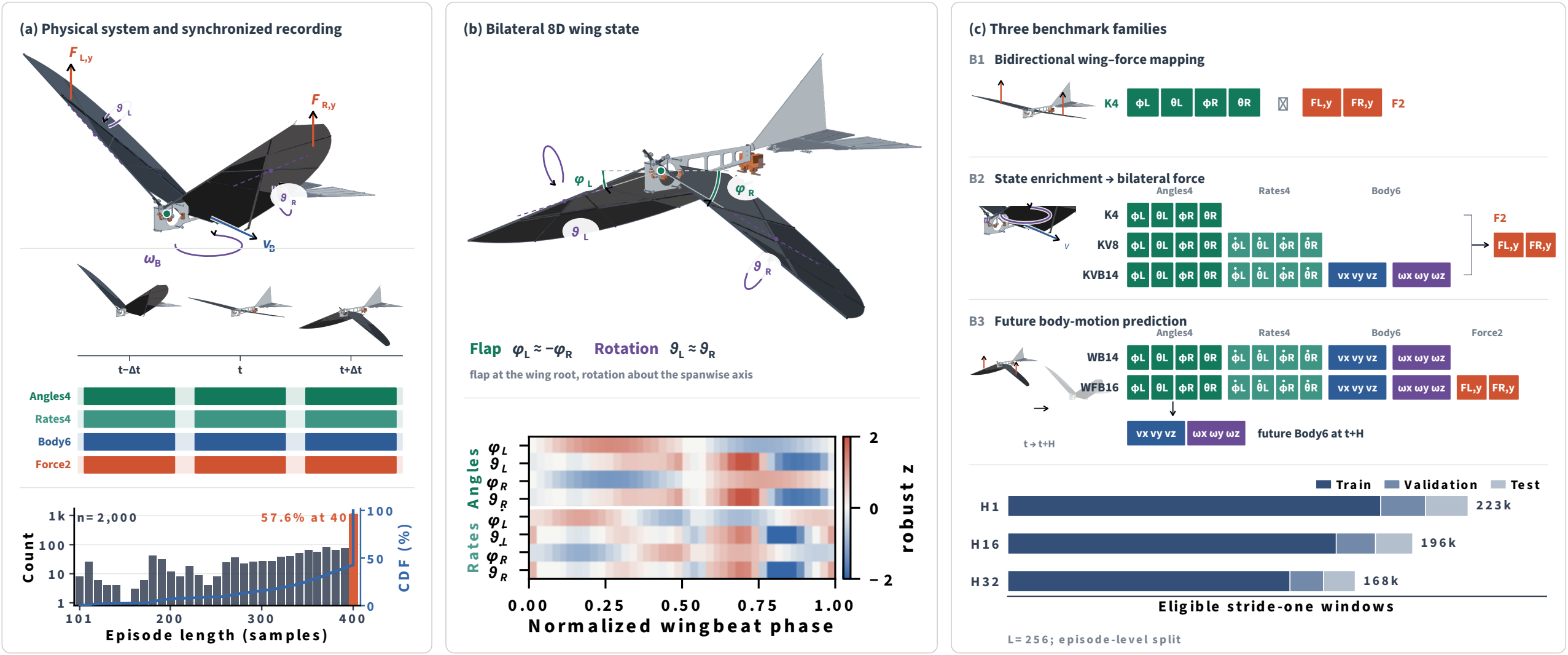

Fig. 2. **Overview of FlapKAD-State.** (a) Bilateral wing angles and rates, body motion, and left and right vertical forces, synchronized at 50 Hz; the episode-length distribution shows the variable durations. (b) The bilateral wing state of four angles and four angular rates, shown as a phase-conditioned atlas over the wingbeat cycle. (c) The three benchmark families: bidirectional wing–force mapping, state enrichment for force prediction, and future body prediction from matched state-only and force-conditioned inputs.

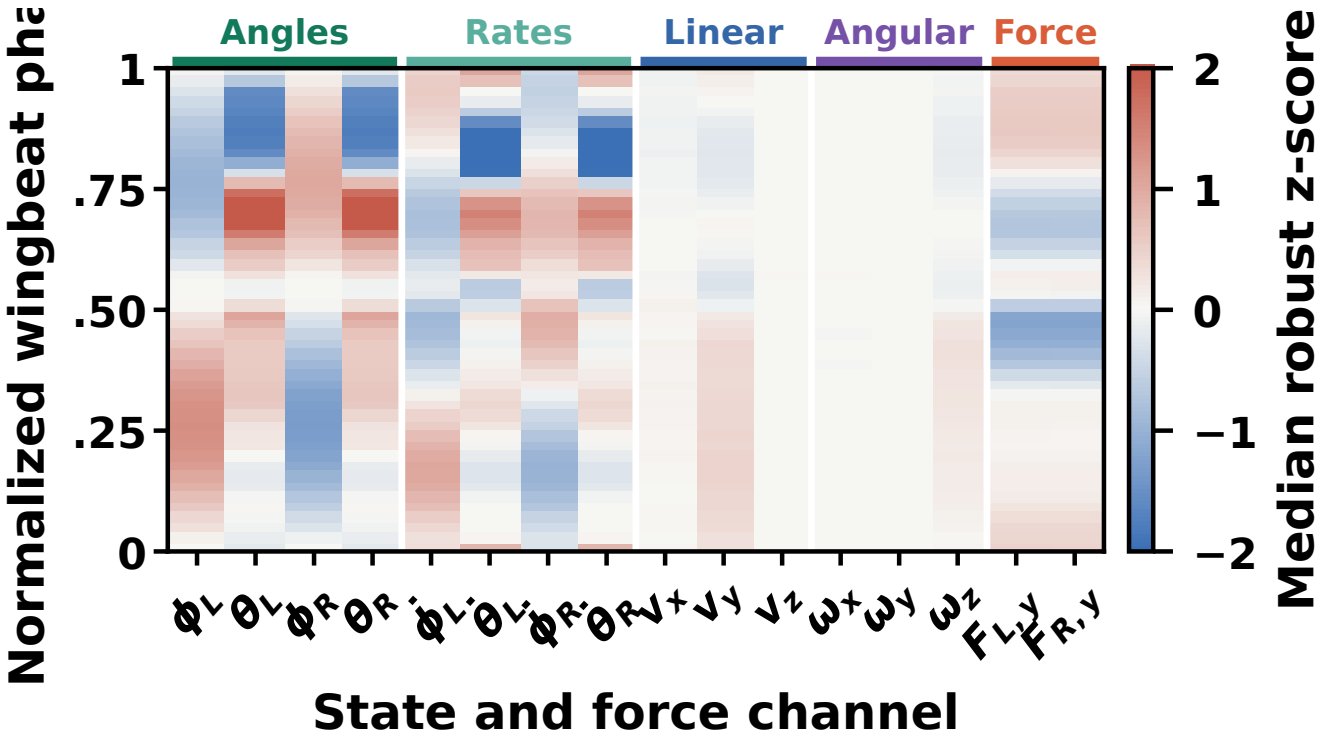

Fig. 3. **Phase-resolved state and force atlas.** Bilateral wing angles and rates, body linear and angular velocities, and aerodynamic forces over a normalized wingbeat cycle.

Both are computed on all samples and separately for each half-stroke, which tests the odd symmetry $C_N(-\alpha) = -C_N(\alpha)$ that a sign-folded input would hide. A two-sample Kolmogorov–Smirnov test on $|\tilde{C}_N|$, after scaling by $\hat{\gamma}$, measures whether the platforms occupy the same region of the law. A single scale that yields high $R^2_{\mathrm{shape}}$ in both half-strokes is the condition under which a model trained on the dataset can be transferred by recalibrating its output scale alone.

## IV. Dataset Construction and Audits

**Episode selection.** Each episode starts from a reset state followed by a settling interval during which body motion and aerodynamic loading are suspended, so reset transients are never logged; a further initial transient is removed before screening. An episode is excluded if any released channel is non-finite, if its retained duration is too short, if bilateral wing speed exceeds the prescribed limit, or if the aggregate aerodynamic load leaves the admissible range. The 2,000 retained episodes span 100–400 valid samples (2–8 s, median 400), and every state and force channel is finite with non-zero variance over the valid records.

**Force closure.** The interface releases the vertical component of each wing's force, $F_{L,y}$ and $F_{R,y}$; the net load $F_{\mathrm{net},y} = F_{L,y} + F_{R,y}$ is derived, not a separate target. The residual between the simulator's aggregate load and the bilateral sum, $r_F = F_{\mathrm{main},y} - (F_{L,y} + F_{R,y})$, has a root-mean-square value of $1.53 \times 10^{-7}$ N, so the two bilateral channels account for the full aerodynamic load on the body.

**Bilateral kinematic consistency.** With the mirror convention, the residuals $r_\phi = |\phi_L + \phi_R|$ and $r_\theta = |\theta_L - \theta_R|$ measure the left–right agreement of flap and twist. Both remain small over the wingbeat cycle, while the bilateral forces retain the asymmetry produced by differential flap commands and body motion (Fig. 3).

**Reproducibility.** Masks mark valid positions, standardization uses valid training records only, and every release is tied to a dataset version, a split manifest and the preprocessing statistics, so benchmark results remain comparable across runs.

## V. Benchmark Families

All tasks share one forecasting formulation. A model observes an $L$-step history $\mathbf{z}_{t-L+1:t}$ and predicts a target at $t+H$, with $L = 256$ (5.12 s) and $H \in \{1, 16, 32\}$ (20, 320 and 640 ms, or about 0.05, 1.3–1.5 and 2.7–3.1 wingbeats). Windows use unit stride and are retained only when the full history and target lie within one valid episode, $L-1 \leq t \leq T_i-H-1$ for an episode of valid length $T_i$.

**Benchmark 1: bidirectional wing–force mapping.** With $\mathbf{K}_4(t) = \mathbf{q}(t)$ and the bilateral force $\mathbf{F}(t)$, the forward and

inverse tasks are

$$\widehat{\mathbf{F}}(t+H) = \mathcal{F}_\theta(\mathbf{K}_{4,t-L+1:t}),$$
$$\widehat{\mathbf{K}}_4(t+H) = \mathcal{G}_\psi(\mathbf{F}_{t-L+1:t}). \tag{5}$$

The forward task is the force model a controller needs; the inverse task recovers wing motion from measured loads, as required for diagnosing a vehicle from its force sensor.

**Benchmark 2: state-enriched force prediction.** Three nested inputs,

$$\mathbf{z}_1 = \mathbf{q} \in \mathbb{R}^4, \quad \mathbf{z}_2 = [\mathbf{q}; \dot{\mathbf{q}}] \in \mathbb{R}^8, \quad \mathbf{z}_3 = \mathbf{s} \in \mathbb{R}^{14}, \tag{6}$$

feed a common predictor $\widehat{\mathbf{F}}(t+H) = \mathcal{A}_\eta(\mathbf{z}_{j,t-L+1:t})$, $j \in \{1,2,3\}$. Comparing $\mathbf{z}_2$ with $\mathbf{z}_1$ measures the value of wing rates, and $\mathbf{z}_3$ with $\mathbf{z}_2$ the value of body motion, which on a free-flying vehicle changes the relative flow seen by each wing.

**Benchmark 3: coupled wing–force–body dynamics.** The target is the body motion $\mathbf{b}(t) = [\mathbf{v}_{\mathrm{local}}; \boldsymbol{\omega}_{\mathrm{world}}] \in \mathbb{R}^6$, predicted by matched state-only and force-conditioned models,

$$\widehat{\mathbf{b}}_{\mathrm{state}}(t+H) = \mathcal{D}_\xi(\mathbf{s}_{t-L+1:t}),$$
$$\widehat{\mathbf{b}}_{\mathrm{force}}(t+H) = \mathcal{D}_\zeta([\mathbf{s}; \mathbf{F}]_{t-L+1:t}). \tag{7}$$

The difference between the two measures how much bilateral force history adds to forecasting the vehicle's motion, the quantity that determines whether onboard force sensing is worth its weight.

## VI. Protocol and Models

**Models.** Benchmark 1 compares DLinear, NLinear, GRU, TCN, PatchTST, TimesNet and iTransformer. Benchmarks 2 and 3 compare Ridge regression, a two-layer GRU, TSMixer, a grouped-state MLP that encodes wing and body channels separately before fusion, TimeXer, PySINDy (polynomial library, sequentially thresholded least squares) and a Neural ODE (fixed-step Runge–Kutta), with persistence as a reference for body motion. Together they cover linear, recurrent, temporal-mixing, sparse-identification and continuous-time inductive biases. TimeXer also observes the target history and is reported separately. PySINDy and the Neural ODE treat body motion as the dynamical state and the remaining channels as exogenous inputs, held constant over the forecast horizon. The test partition stays sealed during development; runtime, memory and software versions are documented with the release.

**Training.** All models share the episode-level split, training-only standardization and the same optimization budget. Stochastic models are run with three seeds and reported as mean ± sample standard deviation; deterministic models are fitted once after validation-based hyperparameter selection. Checkpoints are selected on validation episode-balanced MSE.

**Metrics.** Predictions are mapped back to physical units before scoring. We report MSE; episode-balanced MSE, which averages the per-episode MSE so that long episodes do not dominate; MAE; and the 95th percentile of the absolute scalar error.

TABLE I
**Benchmark 2: state enrichment.** Test MSE in physical units for nested inputs $\mathbf{z}_1$ (angles), $\mathbf{z}_2$ (+ rates) and $\mathbf{z}_3$ (+ body motion). GRU and TSMixer: mean ± s.d. over three seeds.

| Model | Input | $H = 1$ | $H = 16$ | $H = 32$ |
|---|---|---|---|---|
| Ridge | $\mathbf{z}_1$ | 2.688 | 3.136 | 3.680 |
| | $\mathbf{z}_2$ | 2.689 | 3.133 | 3.678 |
| | $\mathbf{z}_3$ | **1.850** | **2.480** | **3.091** |
| GRU | $\mathbf{z}_1$ | $3.494 \pm .095$ | $3.761 \pm .019$ | $4.093 \pm .003$ |
| | $\mathbf{z}_2$ | $3.475 \pm .094$ | $3.766 \pm .023$ | $4.091 \pm .010$ |
| | $\mathbf{z}_3$ | $\mathbf{3.387 \pm .130}$ | $\mathbf{3.757 \pm .038}$ | $\mathbf{4.058 \pm .023}$ |
| TSMixer | $\mathbf{z}_3$ | $\mathbf{0.207 \pm .024}$ | $\mathbf{0.415 \pm .028}$ | $\mathbf{0.567 \pm .015}$ |

TABLE II
**Released dataset summary.**

| Property | Value |
|---|---|
| Episodes / valid records | 2,000 / 720,152 |
| Sampling | 50 Hz, fixed step |
| Episode length | 100–400 samples (2–8 s), median 400 |
| Wing state $\mathbf{q}, \dot{\mathbf{q}}$ | 4 angles + 4 rates |
| Body state | $\mathbf{v}_{\mathrm{local}}$ (3), $\boldsymbol{\omega}_{\mathrm{world}}$ (3) |
| Force target | $F_{L,y}$, $F_{R,y}$ |
| Auxiliary channels | $\alpha_d$, $U_d$, normal/tangential force, attitude |
| Body angular rate | s.d. 0.31 / 0.29 / 0.90 $\mathrm{rad\,s^{-1}}$ ($x/y/z$) |
| Force closure (RMS) | $1.53 \times 10^{-7}$ N |
| Split | episode-level, fixed before windowing |

## VII. Results

**Benchmark 1.** TCN has the lowest forward MSE at every horizon (Fig. 4), while GRU has the lowest 95th-percentile error at $H = 1$: average and tail error rank models differently. Inverse rankings change with horizon (GRU, TCN and PatchTST lead at $H = 1$, 16 and 32), and GRU's inverse MSE rises from 0.052 to 0.234.

**Benchmark 2.** Wing rates change Ridge and GRU errors by less than 0.5%: a 256-step angle history already contains the rate information. Body motion reduces Ridge MSE by 31.2%, 20.9% and 15.9% across horizons but GRU MSE by at most 2.6%. With the full state, TSMixer is the most accurate model at every horizon with 0.14 M parameters, and TimeXer does not surpass it despite observing force history.

**Benchmark 3.** Force history reduces Ridge body-motion MSE by 4.6–13.0%, with the largest gains on $v_y$, $v_z$ and $\omega_z$, and reduces Neural ODE MSE by 5.7% and 3.4% at $H = 16$ and 32. It raises GRU MSE by 1.0–8.8%. PySINDy gains 19.9% at one step, and the gain disappears at longer horizons, where future inputs are held constant.

**Summary.** The value of a physical variable depends on how a model represents temporal dynamics: wing rates are redundant given a long angle history, body motion matters most to linear models, and force history helps Ridge and the Neural ODE but not GRU.

## VIII. Discussion

**A matched interface.** FlapKAD-State synchronizes bilateral wing state, body motion and bilateral force within each episode, so forward, inverse, state-enrichment and coupled-dynamics questions are answered on the same episodes, split, normalization and horizons. The results show why this matters: the value of a physical variable is not a property of the variable alone. Wing rates are redundant given a 256-step angle history; body motion reduces Ridge error by 16–31% but GRU error by at most 2.6%, because a linear model uses the added channels directly while a recurrent model must route them through a compressed hidden state; and force history helps Ridge and the Neural ODE but not GRU. PySINDy’s one-step gain and its loss at longer horizons reflect the constant-input rollout, which the matched design makes visible as a property of the forecasting assumption.

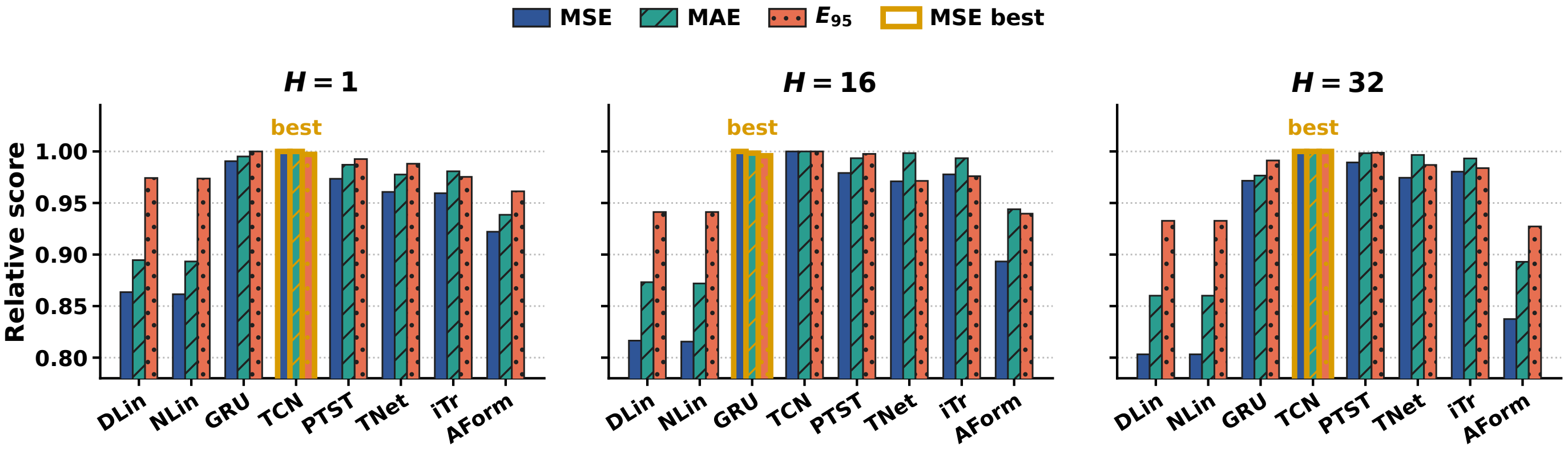

Fig. 4. **Benchmark 1, forward task.** Errors normalized per metric within each horizon; gold outlines mark the MSE-best model.

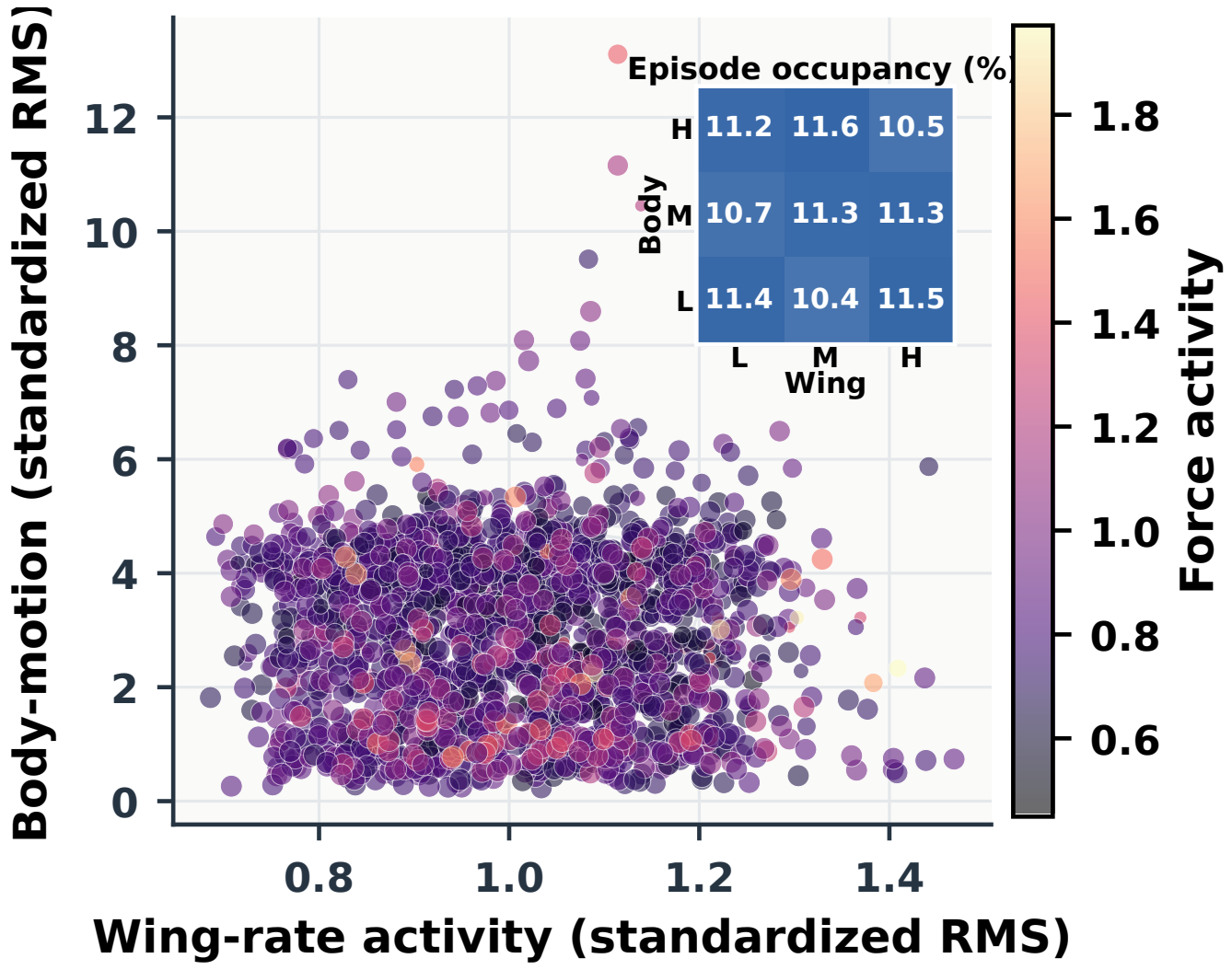

Fig. 5. **Episode-level coverage of wing, body and force activity.** Each cell of the low/medium/high grid of wing-rate and body-motion activity holds 10.4–11.6% of episodes, and force activity varies across the whole range.

**Design rules for flapping-wing learning.** Three follow directly. Test whether a model can exploit a state channel before adding it, since a long history already encodes rates. Evaluate linear and nonlinear models separately, because the same variable helps them by different amounts. Separate the information a variable carries from the rollout assumptions under which it is used.

**From simulation to physical platforms.** The forces come from a fully specified quasi-steady blade-element model, so every channel is observed exactly and the coupled dynamics are reproducible to numerical precision. Transfer to a physical wing additionally requires that the simulated and measured forces obey the same aerodynamic law. The consistency protocol of §III-C, non-dimensional matching, stroke-phase resampling and a single-scale test on the normal-force coefficient, makes this requirement testable, and Stage 2 applies it to a robotic wing in oil and a plate in a water tank. The released auxiliary channels make the same test available to any user with their own platform.

## IX. Conclusion

FlapKAD-State synchronizes bilateral wing motion, body state and bilateral aerodynamic force over 2,000 free-flight episodes, giving flapping-wing robotics one interface for force modeling, inverse modeling, system identification and coupled-dynamics forecasting. Its three benchmark families show that the value of a physical variable depends on the model that uses it: wing rates are redundant given a long angle history, body motion chiefly helps linear force prediction, TSMixer is the strongest full-state force predictor, and force history helps Ridge and the Neural ODE but not GRU. The cross-domain consistency protocol places the simulated forces and physical flapping-wing measurements in common non-dimensional, stroke-phase coordinates, providing the test that any sim-to-real use of the dataset requires.

# References

[1] Shaojie Bai, J. Zico Kolter, and Vladlen Koltun. An empirical evaluation of generic convolutional and recurrent networks for sequence modeling, 2018. URL https://arxiv.org/abs/1803.01271.

[2] Yagiz E. Bayiz and Bo Cheng. State-space aerodynamic model reveals high force control authority and predictability in flapping flight. *Journal of The Royal Society Interface*, 18(181):20210222, August 2021. ISSN 1742-5662. doi: 10.1098/rsif.2021.0222. URL http://dx.doi.org/10.1098/rsif.2021.0222.

[3] Yagiz E. Bayiz and Bo Cheng. State-space aerodynamic model reveals high force control authority and predictability in flapping flight. *Journal of The Royal Society Interface*, 18(181):20210222, 08 2021. ISSN 1742-5689. doi: 10.1098/rsif.2021.0222. URL https://doi.org/10.1098/rsif.2021.0222.

[4] Steven L. Brunton, Joshua L. Proctor, and J. Nathan Kutz. Sparse identification of nonlinear dynamics with control (sindyc), 2016. URL https://arxiv.org/abs/1605.06682.

[5] Ricky T. Q. Chen, Yulia Rubanova, Jesse Bettencourt, and David K Duvenaud. Neural ordinary differential equations. In S. Bengio, H. Wallach, H. Larochelle, K. Grauman, N. Cesa-Bianchi, and R. Garnett, editors, *Advances in Neural Information Processing Systems*, volume 31. Curran Associates, Inc., 2018. URL https://proceedings.neurips.cc/paper_files/paper/2018/file/69386f6bb1dfed68692a24c8686939b9-Paper.pdf.

[6] Si-An Chen, Chun-Liang Li, Nate Yoder, Sercan O. Arik, and Tomas Pfister. Tsmixer: An all-mlp architecture for time series forecasting, 2023. URL https://arxiv.org/abs/2303.06053.

[7] Kyunghyun Cho, Bart van Merrienboer, Caglar Gulcehre, Dzmitry Bahdanau, Fethi Bougares, Holger Schwenk, and Yoshua Bengio. Learning phrase representations using rnn encoder-decoder for statistical machine translation, 2014. URL https://arxiv.org/abs/1406.1078.

[8] Baptiste Corban, Michael Bauerheim, and Thierry Jardin. Discovering optimal flapping wing kinematics using active deep learning. *Journal of Fluid Mechanics*, 974:A54, 2023. doi: 10.1017/jfm.2023.832.

[9] Brian M. de Silva, Kathleen Champion, Markus Quade, Jean-Christophe Loiseau, J. Nathan Kutz, and Steven L. Brunton. Pysindy: A python package for the sparse identification of nonlinear dynamical systems from data. *Journal of Open Source Software*, 5(49):2104, 2020. doi: 10.21105/joss.02104. URL https://doi.org/10.21105/joss.02104.

[10] Michael H. Dickinson, Fritz-Olaf Lehmann, and Sanjay P. Sane. Wing rotation and the aerodynamic basis of insect flight. *Science*, 284(5422):1954–1960, 1999. doi: 10.1126/science.284.5422.1954. URL https://www.science.org/doi/abs/10.1126/science.284.5422.1954.

[11] Bluest Lan, You-Jun Lin, Yu-Hsiang Lai, Chia-Hung Tang, and Jing-Tang Yang. A neural network approach to estimate transient aerodynamic properties of a flapping wing system. *Drones*, 6(8), 2022. ISSN 2504-446X. doi: 10.3390/drones6080210. URL https://www.mdpi.com/2504-446X/6/8/210.

[12] Yong Liu, Tengge Hu, Haoran Zhang, Haixu Wu, Shiyu Wang, Lintao Ma, and Mingsheng Long. itransformer: Inverted transformers are effective for time series forecasting, 2024. URL https://arxiv.org/abs/2310.06625.

[13] Yuqi Nie, Nam H. Nguyen, Phanwadee Sinthong, and Jayant Kalagnanam. A time series is worth 64 words: Long-term forecasting with transformers, 2023. URL https://arxiv.org/abs/2211.14730.

[14] Sanjay P. Sane. The aerodynamics of insect flight. *Journal of Experimental Biology*, 206(23):4191–4208, 12 2003. ISSN 0022-0949. doi: 10.1242/jeb.00663. URL https://doi.org/10.1242/jeb.00663.

[15] Hadar Sharvit, Raz Karl, and Tsevi Beatus. A deep inverse-mapping model for a flapping robotic wing. In *The Thirteenth International Conference on Learning Representations*, 2025. URL https://openreview.net/forum?id=254NJe9JEw.

[16] Yuxuan Wang, Haixu Wu, Jiaxiang Dong, Guo Qin, Haoran Zhang, Yong Liu, Yunzhong Qiu, Jianmin Wang, and Mingsheng Long. Timexer: Empowering transformers for time series forecasting with exogenous variables. In A. Globerson, L. Mackey, D. Belgrave, A. Fan, U. Paquet, J. Tomczak, and C. Zhang, editors, *Advances in Neural Information Processing Systems*, volume 37, pages 469–498. Curran Associates, Inc., 2024. doi: 10.52202/079017-0015. URL https://proceedings.neurips.cc/paper_files/paper/2024/file/0113ef4642264adc2e6924a3cbbdf532-Paper-Conference.pdf.

[17] Haixu Wu, Jiehui Xu, Jianmin Wang, and Mingsheng Long. Autoformer: decomposition transformers with auto-correlation for long-term series forecasting. In *Proceedings of the 35th International Conference on Neural Information Processing Systems*, NIPS ’21, Red Hook, NY, USA, 2021. Curran Associates Inc. ISBN 9781713845393.

[18] Haixu Wu, Tengge Hu, Yong Liu, Hang Zhou, Jianmin Wang, and Mingsheng Long. Timesnet: Temporal 2d-variation modeling for general time series analysis, 2023. URL https://arxiv.org/abs/2210.02186.

[19] Ailing Zeng, Muxi Chen, Lei Zhang, and Qiang Xu. Are transformers effective for time series forecasting? In *Proceedings of the Thirty-Seventh AAAI Conference on Artificial Intelligence and Thirty-Fifth Conference on Innovative Applications of Artificial Intelligence and Thirteenth Symposium on Educational Advances in Artificial Intelligence*, AAAI’23/IAAI’23/EAAI’23. AAAI Press, 2023. ISBN 978-1-57735-880-0. doi: 10.1609/aaai.v37i9.26317. URL https://doi.org/10.1609/aaai.v37i9.26317.